\documentclass[11pt]{article}
\usepackage[margin=1in]{geometry}
\usepackage[T1]{fontenc}
\usepackage{lmodern}
\usepackage{booktabs}
\usepackage{longtable}
\usepackage{array}
\usepackage{xcolor}
\usepackage{hyperref}
\usepackage[numbers]{natbib}

\title{Errata for the AutoLogi English verifiers:\\ missing global rules, mis-encoded constraints, and unsatisfiable variants}
\author{Ziqian Zhang\\ Lehigh University}
\date{November 2026}

\begin{document}
\maketitle

\begin{abstract}
AutoLogi \citep{zhu2025autologi} grades open-ended logic-puzzle answers with a program verifier for each puzzle. While using the English test set in our own experiments, we found answers that the official verifier accepts although they break a rule stated in the puzzle text, and correct answers that it rejects. We read the official verifier code of the 93 base puzzles behind the 698 tasks we use, without executing it, and wrote an independent checker for each puzzle from its text. 38 of the 93 base puzzles have a demonstrated verifier error, that is, an inconsistency with the text on at least one complete task (39 if we include base puzzle 139, whose official exemption we treat as a relaxation of the printed rule); 43 have a finding under our classification, and in 37 at least one of our labels changes. The findings include global scenario rules that the format check never tests, constraints encoded differently from their text, format checks stricter or looser than the text, and task variants with no solution. On the 13{,}262 outputs of three Qwen3 models in our experiments, the checker changes 695 labels, a net change of $-2.68$ points in pass rate; the official labels credit the two smaller models with arrangements our checker rejects and fail some answers of the largest that it accepts. These are effects on our outputs under the current checker, not an AutoLogi-wide error rate. We release the checker, the per-puzzle findings and the corrected labels of our outputs under Apache-2.0, and we thank the AutoLogi authors for a benchmark whose open, program-based design made this audit possible.
\end{abstract}

\section{Why we audited}

AutoLogi turns logic puzzles from a source corpus into open-ended tasks: the model must produce an arrangement, and a verifier program generated by a large language model checks the arrangement against the puzzle's constraints \citep{zhu2025autologi}. This design avoids the guessing floor of multiple-choice formats, and it makes every grading decision inspectable.

We used AutoLogi (English, Hugging Face revision \texttt{7ea3583}) as one of five benchmark/model settings in a study of answer verifiers for cheap-to-strong routing \citep{zhang2026routeafter}. A blind audit of 159 sampled AutoLogi outputs, adjudicated by separate model instances that saw neither the generating model nor the official verdict, suggested that the official verifier accepts arrangements that violate rules such as ``exactly five of the six colors are used'' and rejects some correct answers. We therefore audited the verifier code directly.

\section{Method}

\paragraph{Scope.} Our copy of the English test set has 1{,}575 tasks; we use 1{,}572 of them, which come from 206 base puzzles. A base puzzle is a scenario with a pool of constraints; its tasks draw different subsets of the pool. Base-puzzle numbers in this note are our own grouping; Appendix~\ref{app:list} maps each to its line positions in \texttt{AutoLogi\_en.jsonl}. The audit covers the 93 base puzzles behind our Calibration and Test splits (698 tasks). The 113 base puzzles of our training split (874 tasks) were not audited. Three tasks (lines 770 to 772 of \texttt{AutoLogi\_en.jsonl}, base puzzle 151) were excluded before the audit because their verifier raises a \texttt{NameError}.

\paragraph{Reading the official verifier.} For each of the 93 base puzzles, we read its format check (\texttt{inputs\_check}) and constraint functions (\texttt{constraint\_list}) against the puzzle text and recorded every discrepancy. The official code was read only: in this audit it was never executed, imported, or copied into our checker. (The official labels we compare against were produced earlier by running the official evaluation script, \texttt{evaluation/eval.py} at commit \texttt{d67fda1}. That version includes the authors' change to answer extraction of May 6, 2025 (commit \texttt{7ae6ce00}, ``update extract function''): when a response has no fenced code block, the script now parses the last balanced \texttt{\{...\}} or \texttt{[...]} literal instead of reporting an extraction failure. Official labels computed with earlier versions of the script therefore differ from ours.)

\paragraph{Independent checker.} We wrote one module per base puzzle from the natural-language text alone. The modules and the audit notes were written by AI coding agents (Claude Sonnet 5.5) under the supervision of a lead agent and the author; each audit entry was re-verified against the official code and the text, by exhaustive search where stated in the table. Each module has
\begin{itemize}
  \item a scenario check: the answer's structure plus every global rule stated in the scenario paragraph (counts, ``exactly'', ``each \ldots\ only once'', partitions, disjointness);
  \item one function per constraint, keyed by the constraint's normalized text, so that every numbered constraint of every task maps to exactly one function; an unmapped constraint is an error, not a pass;
  \item four to seven hand-constructed test cases, including one valid arrangement and one that satisfies every numbered constraint but breaks a scenario rule.
\end{itemize}
Answers are extracted from the last fenced block or balanced literal after a final-answer cue and parsed with \texttt{ast.literal\_eval}; nothing is evaluated as code. Where the format section fixes a container type (a set, a tuple, integer keys), the checker requires it, as the official code does.

\paragraph{Validation.} On the same 159 sampled AutoLogi outputs that a blind model adjudication had read, the checker agrees with the adjudication on 158 and the official verifier on 139; all three versions of the checker give the same verdict on every one of the 159 cases. This is agreement with a model adjudication on one sample. It is not a human-measured accuracy, and the sample is not an independent held-out set: two of its cases (L0-0473 and L0-0342) were given to the implementer and used as development regression tests. A further spot check of 10 disputed cases was done by two models, not by a person. No independent or human check of the checker was done.

\section{Findings}

Each audit entry was classified; entries that only explain a reading, or record that the official code splits a bundled prompt item into equivalent functions, do not count as findings. In 38 of the 93 base puzzles the official verifier is inconsistent with the text on at least one affected complete task (verified and effective findings); 39 if we include base puzzle 139, whose official exemption we treat as a relaxation of the printed rule. Among them, a global rule is missing in 22 puzzles, a constraint is mis-encoded in 21, a format check is stricter than the text in 2 and looser in 5, and 3 puzzles have tasks with no solution; a puzzle can have several kinds. One of the 38 (base puzzle 156) rests only on Boolean values being accepted as integers. Under our classification, five more base puzzles have findings that do not demonstrate an error on their own: a declared alternative reading (87, 190) or relaxation (139), a fragmentary constraint (124), and a stricter function that is equivalent on every complete task containing it (202). In 37 base puzzles at least one of our outputs changes label; the two sets overlap in 32. Appendix~\ref{app:list} lists every finding by base puzzle.

\paragraph{Global scenario rules the format check does not test.} Many scenarios fix the structure of an arrangement in the opening paragraph, and the numbered constraints assume it. The format checks often test only types and names. Examples:
\begin{itemize}
  \item ``exactly five of the six colors are used'' and ``each color is used in only one rug'' (base puzzles 27, 117, 119);
  \item ``each student displays exactly one oil and one watercolor'' (147, 148, 150);
  \item ``each session is led by a different assistant'' and distinct time slots (13, 80);
  \item ``the project leader is one of the members'' (197, 199).
\end{itemize}
An answer that breaks such a rule can satisfy every numbered constraint, sometimes vacuously, and is then graded correct.

\paragraph{Constraints encoded differently from their text.} Examples:
\begin{itemize}
  \item ``T is performed immediately before F or immediately after R'' is coded with both directions swapped, which rejects a correct sequence (47);
  \item a rule that one book sits on a higher shelf than another accepts both books on the same shelf (12, 162, 163);
  \item ``begins before'' compares screen numbers before start times (108, 109);
  \item ``Quinn or Ruiz can be a member only if leading the project'' passes Quinn as a non-leading member when Ruiz leads (33, 137, 190, 197, 199);
  \item a rule that names only a wall is coded as a fixed upper or lower position (147, 148, 150).
\end{itemize}

\paragraph{Format checks stricter or looser than the text.} Some checks reject answers the text allows, for example a list where the example shows a set (45, 92, 105, 120). Others accept answers the text forbids, for example extra keys or Boolean values as integers (61, 92, 156, 176).

\paragraph{Task text.} Five tasks have no solution under the text as we read it, and nine under the printed rules, counting base puzzle 139's four. In detail:
\begin{itemize}
  \item \emph{no solution under the text}: five tasks of base puzzles 131, 150 and 152 (lines 1573; 1566 and 1571; 1561 and 1568);
  \item \emph{no solution under the printed rule of base puzzle 139}: four tasks (lines 1321, 1325, 1342 and 1354) are solvable only if the rule is relaxed as the official verifier does;
  \item \emph{no solution under a particular reading}: two tasks of base puzzle 108 when ``consecutive'' means start hours one hour apart, the checker's reading; two tasks of 87 (lines 1109 and 1121) under the strict reading of ``exactly two consecutive''; and four tasks of 61 when batch days must be in chronological order. For 87 and 61 the checker's chosen interpretation admits a solution; the effect of the alternative is reported under Limitations;
  \item \emph{fragmentary constraint}: base puzzle 124, whose scenario is truncated and one of whose constraints is a fragment.
\end{itemize}
In two base puzzles, a constraint is a fragment or two constraints conflict, so the checker marks their tasks indeterminate (124, 152).

\section{Prior reports}

We searched for earlier reports of these problems on October 25, 2026 and logged 44 sources:
\begin{itemize}
  \item the official repository (\url{https://github.com/8188zq/AutoLogi}): all issues, pull requests and commits;
  \item the arXiv record, which has only version 1;
  \item the alphaXiv page of the paper;
  \item 26 citing papers found through Semantic Scholar, 18 of them read in full text;
  \item the Hugging Face dataset and its discussions;
  \item benchmark-revision work, namely the Platinum benchmarks \citep{vendrow2025platinum} and MMLU-Redux \citep{gema2024mmluredux};
  \item arXiv queries for label-error audits of reasoning and logic-puzzle benchmarks.
\end{itemize}
None of these sources reports a missing global rule, a mis-encoded constraint, an unsatisfiable task, or an extraction failure in AutoLogi. The verifier code in \texttt{testing-data/AutoLogi\_en.jsonl} has not changed since the data upload on February 17, 2025, and the repository has no errata file. The only related public change is the authors' extraction update described in Section~2.

The search has gaps. We could not search the general web, Google Scholar, or social media, and the record endpoints of DBLP and Semantic Scholar did not respond. A report in a venue we could not reach would not have been found.

\section{Effect on labels}

The checker regraded all 13{,}262 AutoLogi outputs of our experiments on the 698 audited tasks: eight samples per task at temperature 0.7 and one greedy answer from Qwen3-0.6B and Qwen3-1.7B, and one greedy answer from Qwen3-8B (Table~\ref{tab:relabel}).

\begin{table}[h]
\centering
\small
\begin{tabular}{lrrrrr}
\toprule
Model, sampling & Outputs & Official & Checker & Pass $\to$ fail & Fail $\to$ pass \\
\midrule
Qwen3-0.6B, pilot & 200 & 0.420 & 0.340 & 16 & 0 \\
Qwen3-0.6B, $T = 0.7$ & 5{,}584 & 0.375 & 0.350 & 182 & 38 \\
Qwen3-0.6B, greedy & 498 & 0.363 & 0.345 & 13 & 4 \\
Qwen3-1.7B, pilot & 200 & 0.650 & 0.630 & 9 & 5 \\
Qwen3-1.7B, $T = 0.7$ & 5{,}584 & 0.628 & 0.595 & 275 & 90 \\
Qwen3-1.7B, greedy & 498 & 0.610 & 0.592 & 16 & 7 \\
Qwen3-8B, greedy & 698 & 0.764 & 0.781 & 14 & 26 \\
\midrule
All & 13{,}262 & 0.516 & 0.489 & 525 & 170 \\
\bottomrule
\end{tabular}
\caption{Pass rates under the official and checker labels on the audited tasks (our outputs; pilot: one draw on 200 Calibration tasks). Pass $\to$ fail: accepted by the official verifier, rejected by the checker. For the two smaller models the shifts range from $-8.0$ points (Qwen3-0.6B pilot) to $-1.8$ points; Qwen3-8B gains $+1.7$ points.}
\label{tab:relabel}
\end{table}

\begin{itemize}
  \item \textbf{Direction.} Under the checker's policy, the official labels credit the smaller models with arrangements the checker rejects and fail some answers of the largest model that the checker accepts. For Qwen3-1.7B at temperature 0.7, the checker disagrees with 275 of the 3{,}509 official passes (7.8\%).
  \item \textbf{Where the changes come from.} Most pass-to-fail changes come from missing global rules (base puzzles 150, 27, 148, 64, 80), from mis-encoded constraints (109, 108), and from base puzzle 139 (15 outputs). Of the 170 fail-to-pass changes, 167 are verifier rejections and 3 are extraction failures of the official pipeline; 59 of them are conditional passes on the fragment tasks of base puzzle 124.
  \item \textbf{Concentration.} The changes fall in 37 of the 93 base puzzles; Appendix~\ref{app:list} gives the changed labels per finding. A benchmark-level pass rate moves by a few points, while the label error on an affected puzzle can be much larger.
\end{itemize}

\paragraph{What this means for work that uses AutoLogi.}
\begin{itemize}
  \item Pass rates on the English set are likely overstated for models that produce plausible but structurally invalid arrangements, and understated for models whose correct answers the format check rejects. On our three models the two errors move in opposite directions, so the gap between a small and a large model is understated (from 38.9 to 43.1 points between Qwen3-0.6B at $T = 0.7$ and Qwen3-8B).
  \item Comparisons between models with different error profiles may change by more than either model's shift; per-puzzle analyses are affected most.
  \item AutoLogi's verifiers also drive rejection sampling for its training data \citep{zhu2025autologi}. Verifiers with missing rules can admit invalid arrangements as positive examples. We did not audit the training data.
  \item In our own study, no hypothesis-test decision changes under the checker's labels, and two descriptive statements change: a selection count (16 instead of 17 tasks) and the selected policy of one cost comparison. Three others now sit within about 0.001 of their thresholds: whether that policy meets its target, the sign of one Calibration--Test shortfall, and which setting gives the lower end of one AUROC range \citep{zhang2026routeafter}.
\end{itemize}

\section{Release}

\begin{itemize}
  \item \textbf{Checker.} The modules for all 206 base puzzles, with the extraction code and a script that grades outputs against the user's own copy of \texttt{AutoLogi\_en.jsonl}; the package is at \url{https://huggingface.co/datasets/red-flag-research/autologi-independent-checker}. Its file manifest has SHA-256 \texttt{8c4e4135c6957599\allowbreak 747bfba72cbbd4e6\allowbreak 31eadd487e70e92b\allowbreak 3b027e58265d31c0} (220 files). Constraints are identified by SHA-256 hashes of their normalized text and scenarios by offset, length and hash; tasks are named by their line in the pinned public file.
  \item \textbf{Findings.} The per-puzzle list in Appendix~\ref{app:list}, as a machine-readable file with the base-puzzle id, the kind of finding, the official function concerned, and the affected task ids.
  \item \textbf{Labels.} Official and checker labels for our 15{,}010 outputs (13{,}262 on the audited tasks and 1{,}748 on training-split tasks), keyed by output index and by line in \texttt{AutoLogi\_en.jsonl}; the model outputs themselves are not part of the release.
  \item \textbf{License facts.} We state these facts and make no legal judgment.
  \begin{itemize}
    \item The Hugging Face dataset card of \texttt{qzhu/AutoLogi} declares Apache-2.0. The dataset files contain the verifier code.
    \item The GitHub repository has no license file.
    \item The puzzles derive from LSAT logic games, whose questions are published by the Law School Admission Council; we did not check the licenses of the intermediate source corpora.
    \item The release contains no puzzle sentences, quoted or reworded, and no official verifier code. The group modules encode each rule as a function over entity names and answer-format keys, kept under the stated exception. It has: checker logic keyed by hashes of the constraint text; line positions in \texttt{AutoLogi\_en.jsonl}; corrected labels; the audit table; and the modification notice that Apache-2.0 asks for. Without the inputs that are not released, only the totals of the saved labels can be reproduced from it.
    \item Our checker code, labels and audit exports are released under Apache-2.0, with the licence text in the package.
  \end{itemize}
\end{itemize}

\section{Limitations}

\begin{itemize}
  \item \textbf{Model, not human, adjudication.} The checker modules were written with AI assistance, and the validation sample was adjudicated by model instances. Agreement with the model adjudication on 158 of 159 sampled outputs is not a human accuracy, includes two development regression cases, and does not cover every base puzzle or every constraint. No human check of the checker has been done.
  \item \textbf{Coverage.} We audited 93 of the base puzzles of the English set, the Chinese set not at all, and the training data not at all.
  \item \textbf{Reading choices.} Some texts admit more than one reading: bundled multi-sentence constraints, ``consecutive'' in a multi-screen schedule, conditional order rules. Each module records its reading. The net change in pass rate is $-2.68$ points under our readings, $-3.01$ if base puzzle 61 requires chronological batch days instead of the checker's chosen interpretation, $-2.68$ under a conditional reading of base puzzle 117 and under the official reading of base puzzle 190, and $-2.56$ if the printed rule of base puzzle 139 is relaxed as the official verifier does.
  \item \textbf{Unsatisfiable and indeterminate tasks.} Tasks with no solution under the text are kept and graded as unsolvable (every answer fails); tasks with a fragmentary or conflicting constraint are marked indeterminate by task id (11 tasks) and reported separately. Excluding the indeterminate tasks leaves 518 pass-to-fail and 111 fail-to-pass changes (net $-3.12$ points). Checker passes on the fragment tasks are conditional: they hold for the visible constraints only. Excluding the five tasks with no solution under the text gives a net change of $-2.57$ points.
  \item \textbf{Strict format.} Like the official code, the checker enforces the container types fixed by each task's format example; accepting equivalent containers instead gives a net change of $-2.24$ points.
\end{itemize}

\section*{Acknowledgments}

We thank Qin Zhu, Fei Huang, Runyu Peng, Keming Lu, Bowen Yu, Qinyuan Cheng, Xipeng Qiu, Xuanjing Huang, and Junyang Lin for AutoLogi. Its program verifiers, released code, and open data are what made a line-by-line audit possible. We wrote to the authors before posting this note. We follow the example of GSM8K-Platinum \citep{vendrow2025platinum} in reporting benchmark label errors as a correction to build on.

\bibliographystyle{plainnat}
\bibliography{refs}

\appendix
\section{Findings by base puzzle}
\label{app:list}

Each row is one finding of the verified audit table (findings only; explanatory entries omitted). Where: the part of the official verifier or of the task text concerned. Like the release, the table gives no description in words and withholds official function names that describe a rule, shown as (named); the released table lists the public lines of every affected task, where the rule can be read. Kinds marked $^*$ do not demonstrate a task-level error: reading choices, a fragment, or a difference without effect. Tasks: affected tasks of the 698 audited. Labels: our outputs changed from official pass to checker fail / from official fail to checker pass on those tasks. The full table, with line numbers in \texttt{AutoLogi\_en.jsonl} and constraint-text hashes, is part of the release.

{\small
\begin{longtable}{rll>{\raggedright\arraybackslash}p{0.33\linewidth}rr}
\toprule Puzzle & Kind & Where & Official function & Tasks & Labels \\ \midrule \endhead
\bottomrule \endfoot
8 & mis-encoded & constraint & constraint\_4 & 8 & 2/1 \\
12 & mis-encoded & constraint & constraint\_3 & 6 & 18/9 \\
12 & mis-encoded & constraint & constraint\_4 & 5 & 14/5 \\
13 & missing rule & format check & inputs\_check & 8 & 1/0 \\
23 & mis-encoded & constraint & constraint\_1, constraint\_13 & 12 & 14/10 \\
23 & mis-encoded$^*$ & constraint & constraint\_13 & 1 & 1/7 \\
23 & mis-encoded & constraint & constraint\_10 & 4 & 3/7 \\
27 & missing rule & format check & inputs\_check & 7 & 70/0 \\
27 & missing rule & format check & inputs\_check & 7 & 70/0 \\
31 & format stricter & format check & inputs\_check & 4 & 0/0 \\
33 & mis-encoded & constraint & constraint\_1 & 8 & 0/0 \\
40 & mis-encoded & constraint & constraint\_1 & 5 & 0/29 \\
40 & mis-encoded & constraint & constraint\_2 to constraint\_5 & 4 & 0/24 \\
40 & format looser & format check & inputs\_check & 5 & 0/29 \\
41 & missing rule & format check & inputs\_check & 10 & 3/0 \\
43 & mis-encoded & constraint & constraint\_3 & 3 & 0/5 \\
47 & mis-encoded & constraint & constraint\_1 & 7 & 2/32 \\
61 & reading-dependent$^*$ & task text & -- & 11 & 0/9 \\
61 & format stricter & format check & inputs\_check & 3 & 0/9 \\
61 & format looser & format check & inputs\_check & 11 & 0/9 \\
63 & mis-encoded & constraint & constraint\_1 & 4 & 2/1 \\
63 & reading-dependent$^*$ & constraint & constraint\_4 & 5 & 5/1 \\
63 & missing rule & format check & inputs\_check & 5 & 5/1 \\
63 & missing rule & missing function & (no function) & 2 & 0/0 \\
64 & missing rule & format check & inputs\_check & 7 & 56/0 \\
64 & mis-encoded & constraint & constraint\_5 & 7 & 56/0 \\
80 & missing rule & format check & inputs\_check & 6 & 38/0 \\
87 & reading-dependent$^*$ & constraint & constraint\_2 & 9 & 0/1 \\
87 & mis-encoded$^*$ & constraint & constraint\_5 & 6 & 0/0 \\
87 & reading-dependent$^*$ & task text & -- & 11 & 0/1 \\
92 & missing rule & format check & inputs\_check & 8 & 4/0 \\
92 & format looser & format check & inputs\_check & 8 & 4/0 \\
108 & mis-encoded & constraint & constraint\_1, constraint\_5 & 8 & 28/4 \\
108 & reading-dependent$^*$ & task text & -- & 2 & 3/0 \\
108 & reading-dependent$^*$ & constraint & constraint\_7 & 2 & 3/0 \\
109 & mis-encoded & constraint & constraint\_1 & 7 & 28/0 \\
109 & reading-dependent$^*$ & constraint & constraint\_6, constraint\_8 & 3 & 7/0 \\
111 & missing rule & format check & inputs\_check & 8 & 5/1 \\
111 & mis-encoded & constraint & constraint\_7 & 2 & 0/1 \\
117 & missing rule & format check & inputs\_check & 8 & 10/0 \\
117 & missing rule & format check & inputs\_check & 8 & 10/0 \\
117 & reading-dependent$^*$ & constraint & constraint\_7 & 2 & 0/0 \\
119 & missing rule & format check & inputs\_check & 8 & 15/0 \\
119 & missing rule & format check & inputs\_check & 8 & 15/0 \\
124 & fragment$^*$ & constraint & constraint\_6 & 9 & 0/59 \\
130 & format looser & format check & inputs\_check & 7 & 0/0 \\
131 & missing rule & missing function & (no function) & 2 & 0/0 \\
131 & mis-encoded & constraint & constraint\_1, constraint\_6 & 7 & 1/0 \\
131 & missing rule & format check & inputs\_check & 7 & 1/0 \\
131 & no solution & task text & -- & 1 & 0/0 \\
137 & mis-encoded & constraint & constraint\_1 & 8 & 3/0 \\
139 & reading-dependent$^*$ & constraint & constraint\_4, constraint\_5 & 8 & 15/0 \\
142 & missing rule & format check & inputs\_check & 7 & 16/0 \\
142 & missing rule & format check & inputs\_check & 7 & 16/0 \\
143 & missing rule & format check & inputs\_check & 6 & 0/0 \\
147 & missing rule & format check & inputs\_check & 8 & 5/0 \\
147 & mis-encoded & constraint & constraint\_6 & 8 & 5/0 \\
147 & mis-encoded & constraint & constraint\_4 & 4 & 3/0 \\
148 & missing rule & format check & inputs\_check & 9 & 59/1 \\
148 & mis-encoded & constraint & constraint\_9 & 1 & 0/1 \\
150 & missing rule & format check & inputs\_check & 9 & 84/1 \\
150 & mis-encoded & constraint & constraint\_4, constraint\_6 & 9 & 84/1 \\
150 & mis-encoded & constraint & constraint\_6 & 5 & 32/1 \\
150 & no solution & task text & -- & 2 & 10/0 \\
151 & mis-encoded & constraint & (named), (named), (named) & 2 & 0/0 \\
151 & mis-encoded & constraint & (named) & 2 & 0/0 \\
151 & missing rule & format check & inputs\_check & 2 & 0/0 \\
151 & reading-dependent$^*$ & task text & -- & 2 & 0/0 \\
152 & missing rule & missing function & (no function) & 3 & 12/0 \\
152 & missing rule & format check & inputs\_check & 3 & 12/0 \\
152 & no solution & task text & -- & 2 & 7/0 \\
156 & format looser & format check & inputs\_check & 5 & 0/0 \\
162 & mis-encoded & constraint & constraint\_4 & 4 & 0/0 \\
163 & missing rule & format check & inputs\_check & 6 & 6/5 \\
163 & mis-encoded & constraint & constraint\_3, constraint\_4 & 3 & 6/5 \\
175 & mis-encoded & constraint & constraint\_5 & 10 & 1/0 \\
175 & mis-encoded$^*$ & constraint & constraint\_7 & 4 & 0/0 \\
176 & missing rule & format check & inputs\_check & 9 & 11/0 \\
190 & mis-encoded$^*$ & constraint & constraint\_1 & 8 & 0/1 \\
190 & reading-dependent$^*$ & constraint & constraint\_5 & 5 & 0/1 \\
197 & missing rule & format check & inputs\_check & 7 & 5/0 \\
197 & mis-encoded$^*$ & constraint & constraint\_1 & 6 & 3/0 \\
199 & missing rule & format check & inputs\_check & 7 & 4/0 \\
199 & mis-encoded$^*$ & constraint & constraint\_1 & 6 & 2/0 \\
202 & mis-encoded$^*$ & constraint & constraint\_6 & 2 & 0/0 \\
\end{longtable}

}

\end{document}